\documentclass[10pt,twocolumn]{article}
\usepackage[preprint]{antintlpaper}
\ifdefined
\fi
\usepackage{colortbl,xspace}

\newcommand{\model}[1]{\textsc{#1}\xspace}

\newcommand{\qwenfour}{\model{Qwen3.5-4B}}
\newcommand{\qwennine}{\model{Qwen3.5-9b}}
\newcommand{\qwenseven}{\model{Qwen3.6-27b}}
\newcommand{\qwenathree}{\model{Qwen3.6-35B-A3B}}

\newcommand{\noskill}{\model{No Skill}}

\newcommand{\llmskill}{\model{LLM Skill}}
\newcommand{\doclora}{\model{Doc-to-Lora}}
\newcommand{\textlora}{\model{Text-to-Lora}}
\newcommand{\latent}{\model{LatentSkill}}
\newcommand{\soft}{\model{SoftSkill}}

\newcommand{\ours}{\model{CompactSkills}}
\newcommand{\skillcompressor}{\model{Skill Compressor}}
\newcommand{\skillinfuser}[1][]{\model{Skill Infuser#1}}

\newcommand{\dataset}[1]{\texttt{#1}\xspace}
\newcommand{\alfworld}{\dataset{ALFWorld}}
\newcommand{\docvqa}{\dataset{DocVQA}}
\newcommand{\livemath}{\dataset{LiveMath}}
\newcommand{\officeqa}{\dataset{OfficeQA}}
\newcommand{\searchqa}{\dataset{SearchQA}}
\newcommand{\spreadsheetbench}{\dataset{Spreadsheet}}
\newcommand{\livemathall}{\dataset{LiveMathematicianBench}}
\newcommand{\spreadsheetbenchall}{\dataset{SpreadsheetBench}}

\newcommand{\avgall}{\mu_{\textsc{all}}}

\usepackage[most]{tcolorbox}

\definecolor{paper-red}{HTML}{de5246}
\definecolor{paper-green}{HTML}{488f31}
\definecolor{oursbg}{RGB}{242,236,250}

\newcommand{\gain}[1]{_{\scriptstyle\textcolor{paper-green}{+#1}}}
\newcommand{\loss}[1]{_{\scriptstyle\textcolor{paper-red}{-#1}}}

\definecolor{darkblue}{rgb}{0,0,0.5}
\hypersetup{colorlinks=true,linkcolor=darkblue}
\AntTitle{CompactSkills: From Textual Skills to Latent Steering for LLM Agents}
\AntAuthors{Weixuan Wang\textsuperscript{1} \and Minghao Wu\textsuperscript{2} \and Wei Wu\textsuperscript{1}}
\AntAffiliations{\textsuperscript{1}Ant International \quad \textsuperscript{2}Alibaba Token Hub, Alibaba Group}
\hypersetup{pdfauthor={Weixuan Wang, Minghao Wu, Wei Wu}}
\AntContact{\href{mailto:wwx552410@ant-intl.com}{\texttt{wwx552410@ant-intl.com}}}
\AntDate{December 4, 2026}
\AntAbstract{
Natural language skills provide reusable procedural knowledge for large language model (LLM) agents that interact with external environments, but keeping full skill descriptions in the input context significantly increases processing costs across turns.
Reducing this overhead requires compact representations that preserve procedural knowledge efficiently and guide the agent's behavior effectively.
In this work, we introduce \ours, which combines skill compression with activation steering through a shared \skillcompressor and \skillinfuser[s].
The compressor maps skill token representations into a fixed number of continuous vectors, and the infusers retrieve steering updates through cross attention using the current hidden states.
We jointly train these modules to match responses from the same frozen LLM with full skill text, then precompute and reuse compact skills across queries and interaction steps without skill text in the input context.
Across six benchmarks and three LLM backbones, \ours improves average accuracy over the baseline without skills and the evaluated skill compression and internalization methods.
Using 32 vectors per skill yields about $50\times$ compression in skill length on average and significantly reduces total token consumption and time to first token relative to full skill text, at the cost of slightly lower average accuracy across the three main backbones.
\ours offers a path toward more efficient and scalable LLM agents by making procedural knowledge reusable across tasks without repeatedly processing full skill descriptions.
}
\begin{document}

\renewcommand{\tableautorefname}{Table}
\renewcommand{\sectionautorefname}{Section}
\renewcommand{\subsectionautorefname}{Section}
\renewcommand{\subsubsectionautorefname}{Section}
\renewcommand{\figureautorefname}{Figure}
\renewcommand{\subfigureautorefname}{Figure}

\newcommand{\linenoautorefname}{Line}
\renewcommand{\appendixname}{Appendix}

\makeanttitle

\section{Introduction}
\label{sec:introduction}

\begin{figure}[!t]
    \centering
    \includegraphics[width=\columnwidth]{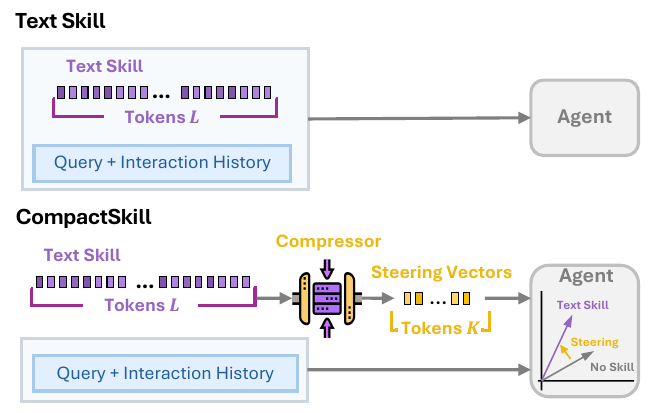}
    \caption{Comparison of text skills and compact skills. Text skills include $L$ skill tokens in the input context alongside the query and interaction history. \ours compresses the skill into $K$ continuous vectors that guide the agent without including the original skill text in the input context, where $K \ll L$.}
    \label{fig:skill_token_distribution}
\end{figure}

Large language model (LLM) agents combine reasoning, planning, and tool use to carry out tasks through interaction with external environments \citep{Zhao2023ExpeLLA,Huang2025WinningGA}.
Their effectiveness depends on procedural knowledge about how to use tools, follow task constraints, and respond to feedback \citep{Yao2022ReActSR,Schick2023ToolformerLM,Yang2024SWEagentAI}.
Natural language skills encode this knowledge as reusable instructions that connect general model capabilities to specific task requirements \citep{yang2026skillopt,Jiang2026SoKAS}.
They let agents reuse expert procedures and lessons from prior executions across queries \citep{Ni2026Trace2SkillDT,anthropic2025agentskills}.
By separating procedural knowledge from model parameters, skills provide a direct way to extend and refine agent behavior through instruction updates without retraining the LLM.

Agents use these skills by including their full descriptions in the LLM's input context \citep{Li2026SkillsBenchBH,Jiang2026SoKAS}.
Across interaction turns, the skill text remains alongside user queries and interaction history, increasing input length and processing cost.
To reduce this overhead, recent work encodes skill information into LoRA adapters, as in \latent~\citep{Yu2026LatentSkillFI}, or continuous embeddings, as in \soft~\citep{Tao2026SoftSkillBC}.
Such compression must preserve reusable procedural guidance within a fixed budget.
The LLM must also be able to apply the relevant guidance as the query and interaction state change.
This leads to our research question: \textit{How can we represent and use natural language skills efficiently while retaining their ability to guide a frozen LLM?}

We address both aspects of this question with \ours, which combines skill compression with activation steering in a frozen LLM (\autoref{fig:skill_token_distribution}).
A shared \skillcompressor maps the LLM's representations of skill tokens into a fixed number of continuous vectors.
At each LLM layer, \skillinfuser[s] use the current hidden states as queries in cross attention over these compact steering vectors, then add the resulting steering vectors to the hidden states.
To jointly train these modules, we use a teacher and a student that share the same frozen LLM but have asymmetric access to skill information.
The teacher reads the full skill text to generate target responses, while the student relies on compact vectors and infusers to answer the same queries.
By minimizing cross entropy on the teacher responses, the compressor learns to encode the skills' procedural knowledge in compact vectors, and the infusers learn to apply this knowledge during generation.
At inference, the vectors depend only on the skill, so we precompute and reuse them across queries and interaction steps without including skill text in the input context.

We evaluate \ours on six benchmarks covering tasks with one or multiple rounds of interaction.
Our main comparison uses three LLM backbones and includes a baseline without skills, full text skills, and existing skill compression and internalization methods.
We measure task accuracy and assess inference efficiency through token consumption and time to first token on \qwennine.
\ours improves average accuracy over the baseline without skills.

We make three contributions:

\begin{itemize}
    \item We propose \ours, which jointly learns to compress natural language skills into reusable vectors and use them to steer a frozen LLM through cross attention (\autoref{sec:method}).

    \item We show that \ours outperforms the evaluated compact skill baselines in average accuracy. Compared with full skill text, it achieves an average skill length compression ratio of about $50\times$ and reduces average time to first token by 31.4\%, but has slightly lower average accuracy (\autoref{sec:experiments} and \autoref{sec:analysis}).

    \item We analyze how representation budgets, extraction layers, skill variants, training across tasks, and infuser design affect compact skill learning. We also examine stronger teachers, a mixture of experts backbone, and the compression of multiple skills together (\autoref{sec:analysis}).
\end{itemize}

\section{Related Work}
\label{sec:related}

\paragraph{Agent Skills and Skill Optimization}
Natural language skills have been widely adopted to enhance the capabilities of LLM-based agents by providing reusable task knowledge and procedural instructions \citep{Zhao2023ExpeLLA,Greshake2023NotWY}. Recent studies have explored automatically acquiring and optimizing these skills \citep{Ouyang2026SkillOSLS,Lu2026SKILL0IA}. Trace2Skill~\citep{Ni2026Trace2SkillDT} distills reusable skills from agent execution trajectories, while SkillRL~\citep{Xia2026SkillRLEA} constructs and evolves skill libraries through reinforcement learning. SkillOpt~\citep{yang2026skillopt} further introduces a systematic optimization framework that refines natural language skills using feedback from agent executions. However, these methods primarily focus on improving the quality of textual skills, which still introduce additional context overhead during inference.


\paragraph{Activation Steering}
Activation steering modifies LLM internal representations to guide model behavior without updating model parameters. Early methods, such as Activation Addition~\citep{Turner2023SteeringLM} and CAA~\citep{Rimsky2023SteeringL2}, construct fixed steering vectors from contrastive activations. Recent studies explore adaptive interventions, including semantics-aware steering~\citep{Wang2024SemanticsAdaptiveAI}, and contextual gating~\citep{Gurgurov2026CompositionalAS}. Unlike these approaches, which primarily focus on controlling specific behavioral attributes, \ours learns compact representations from natural language skills and dynamically steers the LLM, preserving skill guidance without incorporating lengthy skill descriptions into the input context.

\paragraph{Skill Internalization}
Recent studies have explored internalizing natural language skills into model parameters to avoid repeatedly processing lengthy skill descriptions. Prompt compression has attracted increasing attention as an effective approach to reducing the computational overhead of long contexts \citep{Mu2023LearningTC,Chevalier2023AdaptingLM,Lester2021ThePO,Li2021PrefixTuningOC}. Doc-to-LoRA~\citep{Charakorn2026DoctoLoRALT} employs a hypernetwork to transform document contexts into LoRA adapters, while Text-to-LoRA~\citep{Charakorn2025TexttoLoRAIT} generates task-specific LoRA weights from natural language task descriptions. LatentSkill~\citep{Yu2026LatentSkillFI} transforms procedural skill documents into reusable LoRA adapters through document pretraining and success trajectory supervision. SoftSkill~\citep{Tao2026SoftSkillBC} optimizes continuous skill embeddings using ground-truth answers or successful teacher-generated trajectories. However, relying on reference predictions for supervision makes it difficult to disentangle whether performance improvements arise from the acquired skill knowledge or the reference supervision itself.

\paragraph{\ours}
The method combines skill compression with activation steering through a shared mechanism for representing and applying skills. Its \skillcompressor maps natural language descriptions into a fixed number of continuous vectors, keeping skill information outside the input context and separate from the LLM parameters. The \skillinfuser[s] retrieve guidance from these vectors through cross attention, so their interventions depend on the LLM's current hidden states. The compressor and infusers share parameters across skills and tasks, and we reuse each compact skill across queries and interaction steps. We jointly train these modules using responses that the same frozen LLM generates with the full skill text, without ground truth answers (\autoref{sec:method}).

\section{Methodology}
\label{sec:method}

\begin{figure*}[t]
    \centering
    \includegraphics[width=\textwidth]{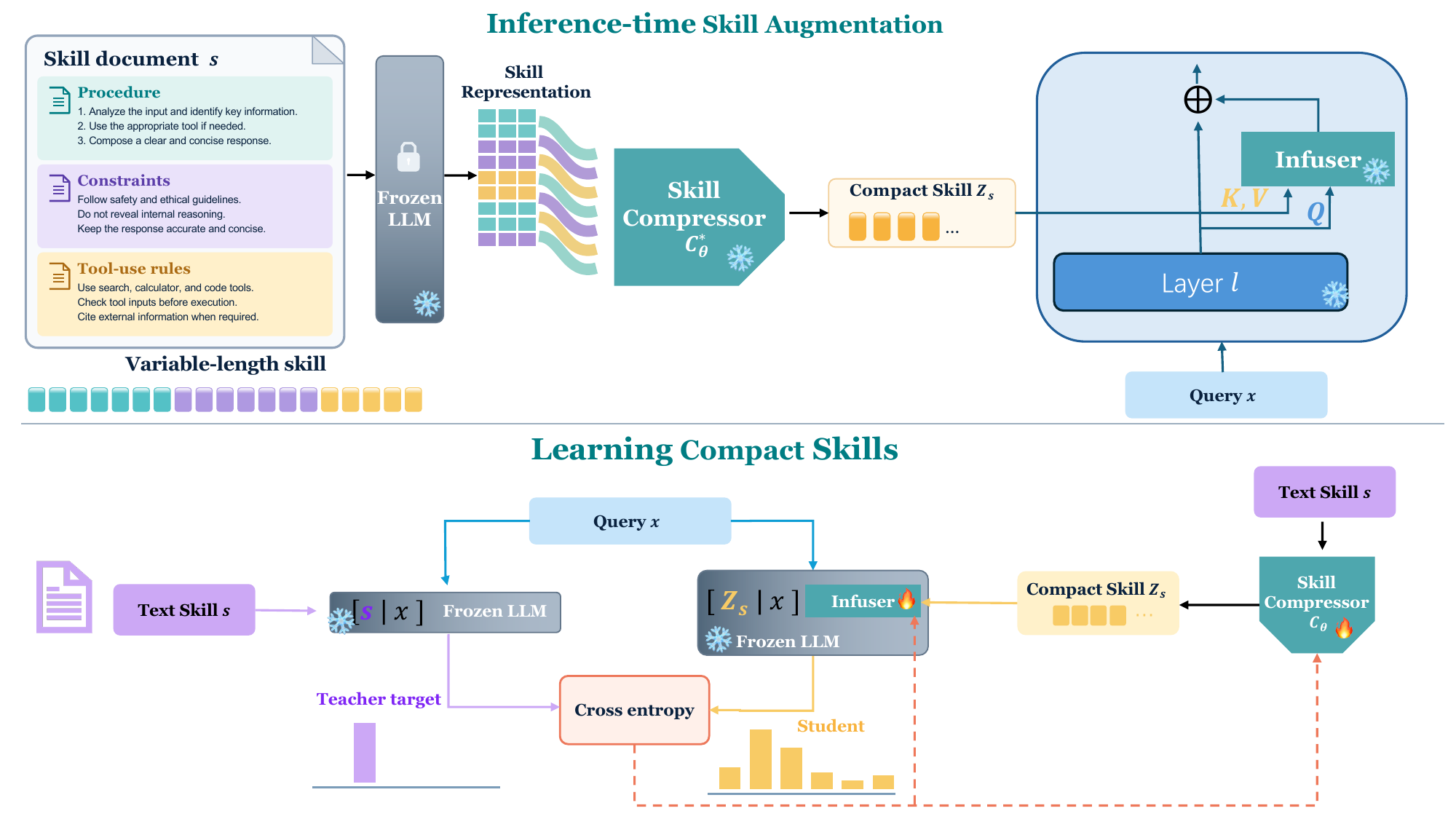}
    \caption{Framework of \ours. Top: compact skill vectors steer a frozen LLM through cross attention and residual updates. Bottom: responses generated with the full skill text supervise joint training of the \skillcompressor and \skillinfuser[s]. The LLM remains frozen, and red dashed arrows indicate gradient flow. 
    }
    \label{fig:framework}
\end{figure*}

In \autoref{fig:framework}, we illustrate the framework of \ours, which aims to preserve the task-guiding capabilities of natural language skills while reducing their inference-time context overhead. Our approach comprises two main stages:

\begin{itemize}
    \item \textbf{Learning Compact Skills}: We jointly train a \skillcompressor and \skillinfuser[s] to learn fixed-length compact representations from natural language skills, using responses generated with the original skills as supervision (see \autoref{sub:method_training}).

    \item \textbf{Inference-Time Skill Steering}: We use the learned compact skills to dynamically intervene the representations of a frozen LLM through cross-attention, without including the original skill descriptions in the input context (see \autoref{sub:method_inference}).
\end{itemize}

By combining these two stages, \ours enables efficient skill-guided inference through reusable compact representations, avoiding the overhead of repeatedly processing lengthy skill descriptions.

\subsection{Learning Compact Skills}
\label{sub:method_training}

We learn compact skills to guide a frozen LLM with a fixed representation budget.
Training proceeds in four steps: skill encoding, skill compression, skill infusion, and joint optimization.

\paragraph{Step 1: Skill Encoding.}
We denote the frozen LLM with parameters $\phi$ by $f_\phi$.
For a skill $s$ with $L_s$ tokens, the hidden state map $f_\phi^{(\ell)}$ returns the token representations at layer $\ell$:
\begin{equation}
    R_s = f_\phi^{(\ell)}(s)
    \in \mathbb{R}^{L_s \times d}
\end{equation}
where $d$ denotes the hidden dimension of the LLM. These representations capture the contextual information of the original skill description. In practice, we extract $R_s$ from the 24-th decoder layer of the frozen LLM.

\paragraph{Step 2: Skill Compression.}
The \skillcompressor $C_\theta$, with trainable parameters $\theta$, maps the token representations to $K$ compact vectors:
\begin{equation}
    Z_s = C_\theta(R_s) \in \mathbb{R}^{K \times d}
\end{equation}
where $K$ denotes the number of compact skill vectors, independent of the original skill length $L_s$. The compressor is shared across different skills and tasks, while the resulting compact representations are specific to each skill. We provide further architectural details in \autoref{sub:appendix_compressor}.

\paragraph{Step 3: Skill Infusion.}
We denote the \skillinfuser[s] at the LLM layers by $I_\psi$ and all their trainable parameters by $\psi$. Each infuser uses the current hidden states to retrieve relevant information from $Z_s$ through cross attention and incorporates it into the model representations through residual updates. This enables the compact skill to dynamically influence the LLM's predictions according to the input context. We describe the detailed intervention process in \autoref{sub:method_inference}.

\paragraph{Step 4: Joint Optimization.}
We jointly train the \skillcompressor and \skillinfuser[s] using a teacher and a student that share the same frozen LLM but have asymmetric access to skill information.
For a skill $s$ and user query $x$, the teacher reads the full skill description and uses the LLM's instruction following ability to generate a response $y^T$.
The student receives the same query but accesses the skill only through $Z_s$ and the \skillinfuser[s].
The student initially lacks a trained mechanism for using these vectors, so the teacher responses provide supervision for learning to convey the skill's guidance through a compact representation.
This setup draws on generalized distillation \citep{LopezPaz2016UnifyingDP} and context distillation \citep{Snell2022LearningDC}.

Matching the teacher responses gives both trainable modules a common objective.
The \skillcompressor learns to retain skill information that helps predict these responses, while the \skillinfuser[s] learn to turn that information into activation updates that guide the frozen LLM.
This couples compression to the frozen LLM's use of skill information, consistent with learning representations that preserve decodable information \citep{Dubois2020LearningOR}.

These teacher responses form the training dataset $\mathcal{D}=\{(s_i,x_i,y_i^T)\}_{i=1}^{N}$.
We minimize the mean token cross entropy under teacher forcing:
\begin{equation}
    \mathcal{L}(\theta,\psi)
    = \operatorname{CE}\big(y^T,p_{\phi,\psi}(\cdot\mid Z_s,x)\big)
\end{equation}
Here, $p_{\phi,\psi}$ denotes the student policy, and $\operatorname{CE}$ averages the cross entropy over tokens within each teacher response and then over training examples.
Each student prediction conditions on the preceding teacher response tokens.
The loss depends on $\theta$ through $Z_s=C_\theta(R_s)$.
We keep $\phi$ frozen and backpropagate through the student to jointly train $C_\theta$ and $I_\psi$ across tasks and skill variants.

In our default architecture, the \skillcompressor uses $K=32$ learned slots and two compression blocks of width 1024, each consisting of cross attention with eight heads followed by a feedforward network with hidden width 4096.
Each \skillinfuser uses cross attention with eight heads and a total bottleneck width of 256, with independent parameters across layers.
We provide details of both architectures in \autoref{sub:appendix_compressor}.

\subsection{Inference-Time Skill Steering}
\label{sub:method_inference}

With the trained \skillcompressor $C_{\theta^*}$ and \skillinfuser[s] $I_{\psi^*}$, we can use compact skills to steer the internal representations of the frozen LLM during inference. Given a natural language skill $s$, we first extract its token-level representations $R_s$ and obtain the corresponding compact skill $Z_s=C_{\theta^*}(R_s)$. Since $Z_s$ depends only on the skill description, it can be precomputed and reused across different user queries or interaction steps.

We apply the same infusion mechanism as in training at each layer. Let $H^{(m)}$ denote the hidden states after the $m$-th frozen layer. These states reflect the query, the response tokens generated so far, and updates from preceding infusers. The corresponding \skillinfuser uses $H^{(m)}$ as queries and $Z_s$ as keys and values:
\begin{equation}
\begin{aligned}
    \Delta H^{(m)} &= \operatorname{CrossAttn}^{(m)}
    (H^{(m)}, Z_s, Z_s),\\
    \widetilde{H}^{(m)} &= H^{(m)} + \Delta H^{(m)}
\end{aligned}
\end{equation}
where $\operatorname{CrossAttn}^{(m)}$ denotes the cross attention operation of the trained infuser at layer $m$ in $I_{\psi^*}$. We pass the updated hidden states $\widetilde{H}^{(m)}$ to subsequent LLM layers to guide response generation.

Unlike conventional activation steering methods that apply fixed steering vectors, \ours dynamically generates steering updates based on both the compact skill and the current hidden states. Since the attention weights depend on the input context, the direction and magnitude of the interventions can adapt to different user queries and generation steps without manually tuning a separate intervention strength.

\section{Experiments}
\label{sec:experiments}

We evaluate the task accuracy and token consumption of \ours, with the experimental setup in \autoref{sec:experiments_setup} and results in \autoref{sec:experiments_results}.

\subsection{Experimental Setup}
\label{sec:experiments_setup}

We present our evaluation tasks, model backbones, implementation details of \ours, and baselines in this section. 

\paragraph{Evaluation Tasks}
Following the evaluation setting of \citet{yang2026skillopt}, we evaluate \ours on six diverse downstream tasks, categorized into two groups:
\begin{itemize}
    \item \textbf{Single-turn Agent Tasks}: \docvqa \citep{Mathew2020DocVQAAD}, \searchqa \citep{Dunn2017SearchQAAN}, and \livemathall \citep{He2026LiveMathematicianBenchAL}.
    \item \textbf{Multi-turn Agent Tasks}: \alfworld \citep{Shridhar2020ALFWorldAT}, which involves embodied interactions of up to 50 steps per episode; \officeqa \citep{OpsahlOng2026OfficeQAPA}, which requires iterative tool use with up to 24 tool calls; and \spreadsheetbenchall \citep{Ma2024SpreadsheetBenchTC}, which involves code generation and execution using an openpyxl/pandas runtime over up to 30 turns.
\end{itemize}

\paragraph{Model Backbones}
In this work, we mainly use \qwennine \citep{qwen3.5} as our model backbone for all the baseline approaches, unless otherwise specified. To further demonstrate the effectiveness of \ours across various model backbones, we include three additional LLMs: \qwenseven~\citep{qwen3.6-27b}, \qwenfour~\citep{qwen3.5}, \qwenathree~\citep{qwen36_35b_a3b}.

\paragraph{\ours (Ours)} 
To train the \skillcompressor, we generate 64 variants for each original skill, with 16 variants from each of four categories: paraphrasing, compression, reordering, and subskill extraction. These variants are paired with user queries from the training splits of the six benchmarks in \citet{yang2026skillopt}, using responses generated with the corresponding natural language skills as supervision. The resulting dataset consists of 5,248 training and 1,195 validation examples. We set the number of latent skill tokens to $K=32$, the index of compacted layer to $\ell=24$, and use the task-specific skills generated by GPT-5.5 from \citet{yang2026skillopt} to produce the compact skills for all evaluations, unless otherwise specified.

\paragraph{Baselines}
We compare \ours against six baseline approaches:
(1) \textbf{\noskill} uses the frozen LLM with the default system prompt of each benchmark, without additional skills.
(2) \textbf{\llmskill} uses a task-specific skill generated by GPT-5.5 from a high-level task description, provided by \citet{yang2026skillopt}.
(3) \textbf{\doclora} learns to compress document context into LoRA weights by distilling a context-aware teacher \citep{Charakorn2026DoctoLoRALT}.
(4) \textbf{\textlora} learns to reconstruct pretrained task-specific LoRA weights from natural language task descriptions \citep{Charakorn2025TexttoLoRAIT}.
(5) \textbf{\latent} learns to transform procedural skill documents into LoRA weights through document pretraining and agent trajectory supervision \citep{Yu2026LatentSkillFI}.
(6) \textbf{\soft} optimizes continuous skill embeddings using ground truth answers as supervision \citep{Tao2026SoftSkillBC}.
For baselines requiring training, we use the same training dataset as \ours where applicable to ensure a consistent comparison.
For each model backbone, the training responses are generated by the corresponding LLM to provide model-specific supervision.

\subsection{Results}
\label{sec:experiments_results}

\begin{table*}[t]
\small
\centering
\begin{tabular}{llllllll}
\toprule
Skill source & $\avgall$ & \alfworld & \docvqa & \officeqa & \searchqa & \livemath & \spreadsheetbench \\
\midrule
\multicolumn{8}{c}{\cellcolor{gray!15}\textbf{\qwenseven}} \\
\noskill
& 47.14 & 32.09 & 80.48 & 27.91 & 77.93 & 24.80 & 39.64 \\
\llmskill
& $63.12\gain{15.98}$
& \textbf{$68.66\gain{36.57}$}
& $82.62\gain{2.14}$
& $31.98\gain{4.07}$
& $81.50\gain{3.57}$
& $58.40\gain{33.60}$
& $55.56\gain{15.92}$ \\
\doclora
& $52.00\gain{4.85}$ 
& $42.54\gain{10.45}$    
& $79.95\loss{0.53}$  
& $29.75\gain{1.84}$    
& $74.00\loss{3.93}$    
& $35.20\gain{10.40}$    
& $50.54\gain{10.90}$  \\
\textlora
& $52.11\gain{4.97}$   
& $40.90\gain{8.81}$    
& $81.07\gain{0.59}$ 
& $28.60\gain{0.69}$    
& $79.79\gain{1.86}$    
& $41.60\gain{16.80}$    
& $40.71\gain{1.07}$ \\
\latent
& $53.29\gain{6.15}$   
& $50.00\gain{17.91}$    
& $81.02\gain{0.54}$  
& $29.65\gain{1.74}$    
& $82.14\gain{4.21}$    
& $36.80\gain{12.00}$    
& $40.14\gain{0.50}$ \\
\soft
& $51.85\gain{4.71}$   
& $33.58\gain{1.49}$    
& $82.62\gain{2.14}$  
& $25.00\loss{2.91}$    
& $81.14\gain{3.21}$    
& $39.20\gain{14.40}$    
& $49.54\gain{9.90}$\\
\rowcolor{oursbg} \textbf{\ours}
& $60.57\gain{13.43}$
& $64.93\gain{32.84}$
& $81.82\gain{1.34}$
& $30.81\gain{2.90}$
& $81.93\gain{4.00}$
& $53.60\gain{28.80}$
& $50.36\gain{10.72}$ \\
\arrayrulecolor{gray!20}\midrule
\multicolumn{8}{c}{\cellcolor{gray!15}\textbf{\qwennine}} \\
\noskill
& 38.29 & 19.40 & 78.61 & 21.51 & 68.71 & 27.20 & 14.29 \\
\llmskill
& $49.29\gain{11.00}$
& $53.73\gain{34.33}$
& $82.09\gain{3.48}$
& $22.09\gain{0.58}$
& $73.79\gain{5.08}$
& $40.80\gain{13.60}$
& $23.21\gain{8.92}$ \\
\doclora
& $39.29\gain{1.00}$   
& $32.84\gain{13.44}$    
& $79.14\gain{0.53}$  
& $20.93\loss{0.58}$    
& $72.21\gain{3.50}$    
& $15.60\loss{11.60}$     
& $15.00\gain{0.71}$ \\
\textlora
& $43.47\gain{5.18}$   
& $44.18\gain{24.78}$    
& $76.67\loss{1.94}$  
& $17.44\loss{4.07}$   
& $71.07\gain{2.36}$    
& $33.60\gain{6.40}$    
& $17.86\gain{3.57}$ \\
\latent
& $44.00\gain{5.71}$   
& $44.18\gain{24.78}$    
& $80.21\gain{1.60}$  
& $21.37\loss{0.14}$    
& $70.93\gain{2.22}$    
& $28.00\gain{0.80}$    
& $19.29\gain{5.00}$ \\
\soft
& $37.45\loss{0.84}$   
& $23.13\gain{3.73}$    
& $80.48\gain{1.87}$  
& $18.02\loss{3.49}$    
& $69.21\gain{0.50}$    
& $19.20\loss{8.00}$    
& $14.64\gain{0.35}$ \\
\rowcolor{oursbg} \textbf{\ours}
& $45.93\gain{7.64}$
& $42.54\gain{23.14}$
& $81.02\gain{2.41}$
& $22.67\gain{1.16}$
& $76.64\gain{7.93}$
& $32.00\gain{4.80}$
& $20.71\gain{6.42}$ \\
\arrayrulecolor{gray!20} \midrule
\multicolumn{8}{c}{\cellcolor{gray!15}\textbf{\qwenfour}} \\
\noskill
& 33.63 & 20.15 & 78.07 & 11.54 & 55.29 & 25.60 & 11.11 \\
\llmskill
& $40.78\gain{7.15}$
& $44.78\gain{24.63}$
& $79.68\gain{1.61}$
& $11.95\gain{0.41}$
& $51.21\loss{4.08}$
& $39.20\gain{13.60}$
& $17.86\gain{6.75}$ \\
\doclora
& $35.48\gain{1.85}$
& $38.06\gain{17.91}$    
& $80.48\gain{2.41}$  
& $11.63\gain{0.09}$    
& $51.00\loss{4.29}$
& $25.60\gain{0.00}$    
& $\phantom{0}6.09\loss{5.02}$  \\
\textlora
& $33.55\loss{0.08}$
& $32.39\gain{12.24}$    
& $76.67\loss{1.40}$  
& $13.95\gain{2.41}$    
& $51.14\loss{4.15}$
& $29.60\gain{4.00}$    
& $\phantom{0}7.53\loss{3.58}$ \\
\latent
& $34.14\gain{0.51}$
& $38.66\gain{18.51}$    
& $78.34\gain{0.27}$  
& $11.74\gain{0.20}$    
& $52.14\loss{3.15}$
& $13.60\loss{12.00}$    
& $10.36\loss{0.75}$ \\
\soft
& $36.08\gain{2.45}$
& $41.79\gain{21.64}$    
& $78.14\gain{0.07}$  
& $\phantom{0}6.40\loss{5.14}$     
& $51.29\loss{4.00}$
& $28.80\gain{3.20}$    
& $10.04\loss{1.07}$ \\
\rowcolor{oursbg} \textbf{\ours}
& $37.80\gain{4.17}$
& $44.03\gain{23.88}$
& $78.34\gain{0.27}$
& $11.63\gain{0.09}$
& $52.00\loss{3.29}$
& $27.20\gain{1.60}$
& $13.57\gain{2.46}$ \\
\arrayrulecolor{black}\bottomrule
\end{tabular}
\caption{
Main results of six benchmarks. All results are evaluated using accuracy. Subscript values indicate absolute changes relative to the \noskill baseline for the same model. Green and red subscripts represent improvements and degradations, respectively.
}
\label{tab:main}
\end{table*}

\autoref{tab:main} compares the task accuracy of \ours with \noskill, full text skills, and skill compression and internalization methods.
We then examine skill length compression and token consumption relative to full skill text.

\paragraph{\ours improves average accuracy and remains close to \llmskill.}
\ours improves average accuracy over \noskill and the evaluated skill compression and internalization methods on each backbone (\autoref{tab:main}).
The largest average gain over \noskill appears on \qwenseven, where accuracy increases from 47.14 to 60.57.
Across tasks, its gains over \noskill are largest on \alfworld and small on \docvqa.
Compared with the compact skill baselines \doclora, \textlora, \latent, and \soft, \ours achieves the highest average accuracy on all three backbones. These results suggest that compact representations combined with context dependent skill retrieval preserve procedural guidance more effectively than the evaluated alternatives.
Despite replacing text skill descriptions with fixed-length latent representations, \ours achieves performance comparable to methods using the original textual skills. 
On \searchqa, \ours exceeds \llmskill on every backbone. However, both methods perform below \noskill on \qwenfour for this task, suggesting that \ours preserves the guidance of the original text skill, including its limitations.

\begin{table}[t]
\centering
\small
\setlength{\tabcolsep}{6pt}
\begin{tabular}{lccc}
\toprule
\textbf{Benchmark}
& \textbf{\# Original}
& \textbf{\# \textsc{Compact}}
& \textbf{Ratio} \\
\midrule
\alfworld         & 2,743 & 32 & 85.72$\times$ \\
\docvqa           & \phantom{0}393   & 32 & 12.28$\times$ \\
\officeqa         & 1,220 & 32 & 38.13$\times$ \\
\livemath         & \phantom{0}661   & 32 & 20.66$\times$ \\
\searchqa        & 1,978 & 32 & 61.81$\times$ \\
\spreadsheetbench & 2,699 & 32 & 84.34$\times$ \\
\midrule
\textbf{Average}
& \textbf{1,616}
& \textbf{32}
& \textbf{50.50$\times$} \\
\bottomrule
\end{tabular}

\caption{Skill length compression with \ours across six benchmarks. Original counts tokens in the full skill description, and Compact counts latent vectors in its compact representation. The compression ratio is the original token count divided by the latent vector count. Average reports the mean across benchmarks.}
\label{tab:token_compression}
\end{table}

\begin{figure*}[t]
    \centering
    \includegraphics[width=\textwidth]{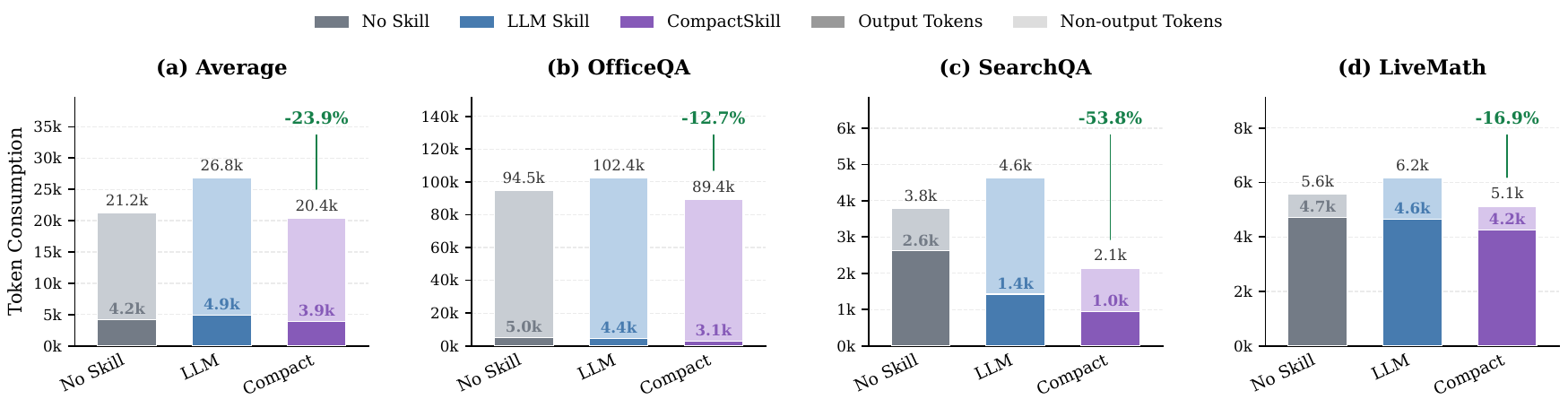}
    \caption{
    Token consumption on \qwennine for three benchmarks and the average across all six benchmarks.
    Dark segments show output tokens, and light segments show all other tokens.
    Green annotations give the percentage reduction in total tokens for \ours relative to \llmskill.
    }
    \label{fig:token_comparison}
\end{figure*}

\paragraph{\ours compresses skill text and reduces token consumption.}
As shown in \autoref{tab:token_compression}, the original skills contain an average of 1,616 tokens across six benchmarks, while \ours represents each skill using only 32 latent tokens, achieving an average compression ratio of $50\times$.
With the same latent token budget for every skill, the compression ratio increases with the original skill length.
\alfworld and \spreadsheetbench have the largest ratios, while \docvqa has the smallest.
We further investigate the impact of compact skills on inference-time token consumption using \qwennine. As shown in \autoref{fig:token_comparison},  on \qwennine, \ours reduces average total token consumption from 26.8K with \llmskill to 20.4K, a 23.9\% reduction.
The relative reduction is larger on \searchqa than on \officeqa and \livemath.
Average output token consumption also decreases by 20.4\%, so the savings include fewer tokens in both the input context and the generated responses.

\section{Analysis}
\label{sec:analysis}

We extend the evaluation of \ours to include time to first token and examine its performance with stronger teachers, a mixture of experts backbone, and multiple skills compressed together.
We also analyze how representation budgets, extraction layers, skill variants, training across tasks, and infuser design affect task accuracy.

\begin{figure}[t]
    \centering
    \includegraphics[width=\columnwidth]{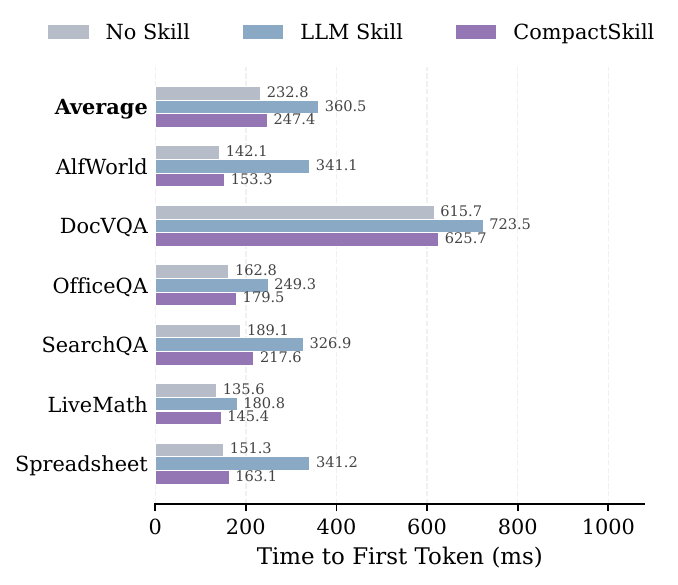}
    \caption{
        Comparison of time-to-first-token on \qwennine across six benchmarks.
    }
    \label{fig:time_to_first_token}
\end{figure}

\paragraph{\ours reduces time to first token.}
We measure time to first token (TTFT), the delay before the first response token, on \qwennine across six benchmarks.
\ours reduces average TTFT from 360.5 ms with \llmskill to 247.4 ms, a 31.4\% reduction (\autoref{fig:time_to_first_token}).
TTFT decreases on every benchmark, with the largest relative reductions on \alfworld and \spreadsheetbench.
Relative to \noskill, the average TTFT overhead is 6.3\% for \ours and 54.9\% for \llmskill.
We repeat each measurement 1,000 times and report the means and standard deviations for each benchmark in \autoref{tab:ttft} (\autoref{sec:appendix_ttft}).



\begin{table*}[t] \small
\centering
\setlength{\tabcolsep}{3.5pt}
\begin{tabular}{lccccccc} 
    \toprule
      Teacher & Avg. & \alfworld & \docvqa & \officeqa & \searchqa & \livemath & \spreadsheetbench \\ \midrule
\multicolumn{8}{c}{\cellcolor{gray!15}\textbf{\qwennine}} \\
\qwennine    & 45.93   & 42.54    & 81.02  & 22.67    & 76.64    & 32.00    & 20.71            \\
\qwenseven  & 52.67   & 60.45    & 81.02  & 22.67    & 76.29    & 52.00    & 23.57            \\
\multicolumn{8}{c}{\cellcolor{gray!15}\textbf{\qwenfour}} \\
\qwenfour   & 37.80   & 44.03    & 78.34  & 11.63    & 52.00    & 27.20    & 13.57            \\
\qwenseven & 47.77   & 64.93    & 79.68  & 12.21    & 73.36    & 40.00    & 16.43           \\ \bottomrule
\end{tabular}
\caption{Effect of teacher choice on \ours across six benchmarks. Each block specifies the frozen student backbone, and the first column identifies the teacher that generates training responses with the full skill text.}
\label{tab:teacher}
\end{table*}

\paragraph{Distillation from a stronger teacher improves average accuracy.}
Our main setting uses the same frozen LLM as teacher and student, with the full skill text available only to the teacher.
We use \qwenseven as a stronger teacher to generate responses with the full skill text.
We train the \skillcompressor and \skillinfuser[s] for \qwennine and \qwenfour on these responses.
Average accuracy increases from 45.93 to 52.67 on \qwennine and from 37.80 to 47.77 on \qwenfour (\autoref{tab:teacher}).
The largest gains appear on \alfworld and \livemath for \qwennine, and on \alfworld and \searchqa for \qwenfour.
These results suggest that stronger teacher responses improve supervision for compact skill learning, while the benefits vary across tasks.

\begin{table}[t] \scriptsize
\centering
\setlength{\tabcolsep}{3pt}
\begin{tabular}{lccccccc} 
    \toprule
Skill source & $\avgall$ & \dataset{ALF.} & \dataset{Doc.} & \dataset{Off.}  & \dataset{Sea.} & \dataset{Liv.} & \dataset{Spr.} \\ \midrule
\noskill  & 37.69   & 27.61    & 33.96  & 33.14    & 74.43    & 32.00    & 25.00            \\
\llmskill & 53.74   & 59.70    & 80.48  & 31.98    & 80.07    & 35.20    & 35.00            \\
\rowcolor{oursbg} \ours      & 53.39   & 58.21    & 80.21  & 30.81    & 77.29    & 39.20    & 34.64           \\ \bottomrule
\end{tabular}
\caption{Accuracy comparison of \noskill, \llmskill, and \ours on the mixture of experts backbone \qwenathree. \dataset{ALF.}, \dataset{Doc.}, \dataset{Off.}, \dataset{Sea.}, \dataset{Liv.}, and \dataset{Spr.} denote \alfworld, \docvqa, \officeqa, \searchqa, \livemath, and \spreadsheetbench, respectively. $\avgall$ denotes mean accuracy across the six benchmarks.}
\label{tab:a3b}
\end{table}

\paragraph{\ours improves average accuracy on a mixture of experts model.}
We evaluate \ours on the mixture of experts (MoE) backbone \qwenathree across six benchmarks.
\ours increases average accuracy from 37.69 with \noskill to 53.39 (\autoref{tab:a3b}).
The average accuracy remains slightly lower than \llmskill, although \ours outperforms it on \livemath.
Compact skill guidance also benefits the evaluated MoE backbone.

\begin{figure}[t]
\centering          
\subcaptionbox{Sensitivity to $K$\label{fig:token}}{\includegraphics[width=0.493\linewidth]{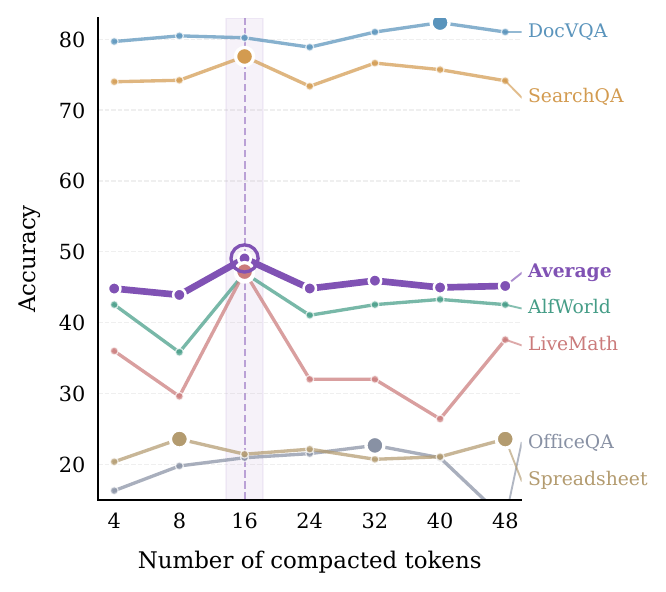}}
\subcaptionbox{Sensitivity to $\ell$\label{fig:layer}}{\includegraphics[width=0.493\linewidth]{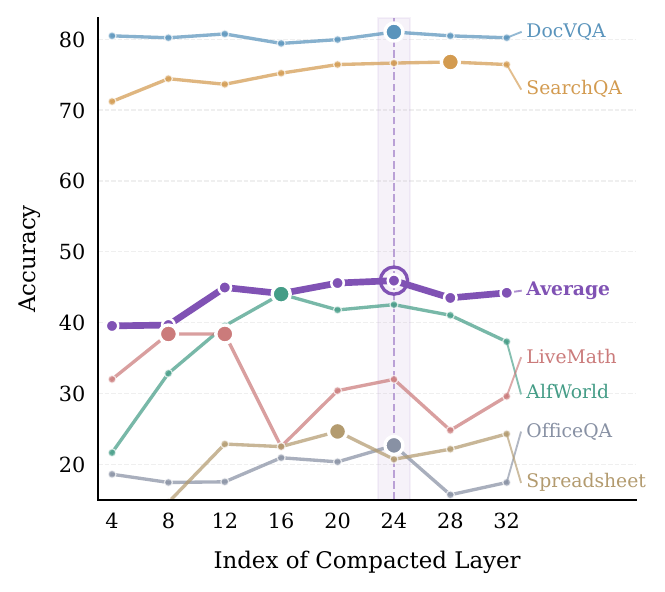}}
\caption{Hyperparameter sensitivity analysis of \ours on \qwennine across six benchmarks.
        The highlighted purple curves indicate average accuracy. The best average performance is achieved at $K=16$ and extraction layer $\ell=24$, respectively.}
\label{fig:hyperparameter}
\end{figure}

\paragraph{More latent tokens and deeper extraction layers do not necessarily improve accuracy.}
We vary the latent token budget $K$ and the layer $\ell$ used to extract skill representations on \qwennine across six benchmarks.
With $\ell=24$, we vary $K$ from 4 to 48.
Average accuracy peaks at $K=16$, while smaller budgets perform worse (\autoref{fig:token}).
The best budget varies across tasks, and larger budgets do not consistently improve accuracy.
$K=16$ produces less stable results on some benchmarks and can perform worse than \noskill (\autoref{tab:token_budget}, \autoref{sec:appendix_token_budget}).
We use $K=32$ as the default budget because it provides more stable performance.
Too few tokens may limit the skill information retained, while additional tokens may introduce redundant representations without improving task guidance.
With $K=32$, we vary the extraction layer $\ell$.
Average accuracy generally increases from early to intermediate layers and peaks at $\ell=24$ (\autoref{fig:layer}).
The best layer varies across tasks, but most tasks achieve their highest accuracy at intermediate layers.
These results suggest that intermediate layers provide more effective representations for skill compression, while deeper layers do not necessarily improve task accuracy.

\begin{table*}[t] \small
\centering
\setlength{\tabcolsep}{3.5pt}
\begin{tabular}{lccccccccc}
\toprule
& \multicolumn{3}{c}{$\avgall$}   & \alfworld & \docvqa & \officeqa & \searchqa & \livemath & \spreadsheetbench \\
         & ACC$\uparrow$   & \#output$\downarrow$ & \#overall$\downarrow$ & \multicolumn{6}{c}{ACC$\uparrow$}                                               \\ \midrule
\noskill  & 38.29 &     4.16K      &   21.17K        & 19.40    & 78.61  & 21.51    & 68.71    & 27.20    & 14.29            \\
\llmskill & \textbf{46.67} &   5.23K        &   56.92K        & \textbf{47.76}    & 79.14  & 19.75    & \textbf{74.64}    & \textbf{41.60}    & 17.14            \\
\ours     & 45.58 &    4.93K       &    21.64K       & 42.54    & \textbf{80.21}  & \textbf{22.09 }   & 72.57    & 36.80    & \textbf{19.29}         \\
\bottomrule
\end{tabular}
\caption{
Accuracy and token consumption on \qwennine with skills from all six benchmarks combined.
\llmskill uses the concatenated skill text, while \ours compresses it into 32 latent tokens shared across tasks.
ACC denotes accuracy, and \# utput and \#overall denote output and total token consumption, respectively.
}
\label{tab:longer}
\end{table*}

\paragraph{\ours retains guidance from multiple skills with lower token consumption.}
We concatenate the natural language skills from all six benchmarks and compress them together into 32 latent tokens.
We use the same compact representation for all tasks on \qwennine.
\ours increases average accuracy from 38.29 with \noskill to 45.58 (\autoref{tab:longer}).
The average accuracy remains slightly lower than \llmskill, although \ours outperforms it on \docvqa, \officeqa, and \spreadsheetbench.
Average total token consumption decreases from 56.92K with \llmskill to 21.64K, a 62.0\% reduction.
Total token consumption remains close to \noskill, and output token consumption also decreases relative to \llmskill.

\begin{figure}[t]
    \centering
    \includegraphics[width=0.8\columnwidth]{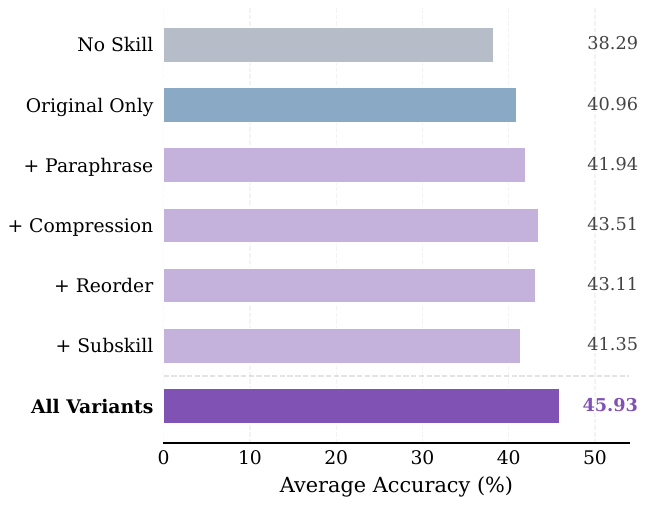}
    \caption{
        Average performance of training with different skill variants on \qwennine across six tasks.
    }
    \label{fig:skill_variants}
\end{figure}

\paragraph{Combining skill variants improves average accuracy.}
We evaluate four types of skill variants for training \ours on \qwennine: paraphrasing, compression, reordering, and subskill extraction.
Using all four types increases average accuracy from 40.96 with the original skills alone to 45.93 across six benchmarks (\autoref{fig:skill_variants}).
Among the individual variant types, compression and reordering give the largest improvements.
Combining all four types achieves the highest average accuracy, suggesting that diverse skill variants help the \skillcompressor learn more effective latent representations.
We report results for each benchmark in \autoref{tab:variants} (\autoref{sec:appendix_variants}).

\begin{table}[t]
\scriptsize
\centering
\setlength{\tabcolsep}{0.8pt}
\begin{tabular}{lcccccc}
\toprule
Source & \alfworld & \docvqa & \officeqa & \searchqa & \livemath & \spreadsheetbench \\ \midrule
\noskill           & 19.40    & 78.61  & 21.51    & 68.71    & 27.20    & 14.29            \\ \midrule
\alfworld          & \textbf{58.96}    & 68.98  & 15.12    & 69.86    & 31.20    & 11.07            \\
\docvqa            & 11.94    & \textbf{79.68}  & 20.35    & 65.29    & 26.40    & \phantom{0}8.57             \\
\officeqa          & 15.67    & 77.54  & \textbf{24.82}    & 68.64    & 14.40    & 11.79            \\
\searchqa          & 4.48     & 69.52  & 20.35    & \textbf{73.36}    & 36.00    & \phantom{0}6.07             \\
\livemath          & 19.40    & 78.61  & 18.60    & 70.00    & \textbf{35.20}    & 13.21            \\
\spreadsheetbench  & 20.90    & 72.46  & 21.51    & 71.07    & 25.60    & \textbf{16.79 }           \\
\rowcolor{oursbg} ALL   	& 42.54	& 81.02	& 22.67	& 76.64	& 32.00	& 20.71         \\
\bottomrule
\end{tabular}
\caption{Accuracy of \ours on \qwennine with the compressor and infusers trained on individual tasks across tasks. Rows identify the training benchmark, and columns identify the evaluation benchmark. ALL denotes joint training on all six benchmarks. Bold values indicate evaluation on the corresponding training task. }
\label{tab:train_one}
\end{table}

\begin{table*}[t]
\centering
\scriptsize
\begin{tabular}{llccccccc}
\toprule
Width $w$ & Heads $h$ & $\avgall$ & \alfworld & \docvqa & \officeqa & \searchqa & \livemath & \spreadsheetbench \\ \midrule
\multirow{3}{*}{128} & 8    & 49.29   & 53.73    & 79.68  & 18.60    & 76.86    & 44.00    & 22.86            \\
                     & 16   & 48.83   & 49.25    & 80.48  & 16.28    & 72.79    & 48.80    & 25.36            \\
                     & 32   & 49.04   & 53.73    & 81.02  & 19.19    & 76.86    & 42.40    & 21.07            \\ \hline
\multirow{3}{*}{256} & 8    & 52.67   & 60.45    & 81.02  & 22.67    & 76.29    & 52.00    & 23.57            \\
                     & 16   & 50.87   & 58.21    & 79.68  & 16.86    & 79.36    & 47.20    & 23.93            \\
                     & 32   & 49.17   & 58.96    & 78.07  & 13.95    & 75.43    & 47.20    & 21.43            \\ \hline
\multirow{3}{*}{512} & 8    & 50.88   & 55.22    & 79.14  & 22.67    & 76.07    & 50.40    & 21.79            \\
                     & 16   & 47.98   & 53.73    & 81.28  & 16.86    & 74.79    & 41.60    & 19.64            \\
                     & 32   & 47.13   & 50.00    & 80.75  & 16.28    & 76.29    & 35.20    & 24.29           \\ \bottomrule
\end{tabular}
\caption{
Accuracy of \ours on \qwennine across six benchmarks with different numbers of attention heads $h$ and bottleneck widths $w$ in the Skill Infusers.
We use \qwenseven as the teacher. $\avgall$ denotes the mean accuracy across the six benchmarks.
}
\label{tab:head_width}
\end{table*}

\paragraph{Training across tasks gives more consistent improvements.}
We train six separate compressors and infusers, one per task, and evaluate each on all six benchmarks using \qwennine.
We compare them with a compressor and an infuser trained on all six tasks (\autoref{tab:train_one}).
Compressors trained on one task improve over \noskill on that task, but often fall below it on other benchmarks.
For example, the compressor trained on \alfworld achieves 58.96 accuracy on that task but performs worse than \noskill on \officeqa and \spreadsheetbench.
Training on all six tasks outperforms \noskill on every benchmark and gives the highest accuracy among these compressors on \docvqa, \searchqa, and \spreadsheetbench.
These results support learning a shared compressor from data across multiple tasks.

\paragraph{More heads and wider infusers do not necessarily improve accuracy.}
We vary the number of attention heads $h\in\{8,16,32\}$ and bottleneck width $w\in\{128,256,512\}$ in the \skillinfuser[s].
We evaluate \ours on \qwennine across six benchmarks, using \qwenseven to generate the training responses.
Eight heads achieve the highest average accuracy at every tested width (\autoref{tab:head_width}).
For every head count, average accuracy increases as the width grows from 128 to 256 but decreases at 512.
At a fixed width, increasing $h$ reduces the dimension of each head to $w/h$, which may limit how each head captures interactions between the current hidden states and the compact skill.
A narrow infuser may restrict the skill information retrieved, while a wider infuser may require more supervision to learn to produce effective steering updates.

\section{Conclusion}
\label{sec:conclusion}

In this paper, we introduce \ours, a framework that combines skill compression with inference time intervention for LLM agents.
By jointly training a \skillcompressor and \skillinfuser[s] using responses generated with the full skill text, \ours learns compact representations that guide a frozen LLM through cross attention.
Experiments across six benchmarks show that \ours improves average accuracy over the baseline without skills and outperforms the evaluated skill compression and internalization methods on all three backbones.
Compared with full text skills, \ours achieves about $50\times$ skill length compression and reduces average time to first token by 31.4\% on \qwennine, while retaining much of their guidance with slightly lower average accuracy.
These findings suggest that compact skills offer a path toward more efficient LLM agents by making procedural knowledge reusable without repeatedly processing long textual skills.

\bibliographystyle{acl_natbib}
\bibliography{custom}

@article{yang2026skillopt,
  title={Skillopt: Executive strategy for self-evolving agent skills},
  author={Yang, Yifan and Gong, Ziyang and Huang, Weiquan and Yang, Qihao and Zhou, Ziwei and Huang, Zisu and Li, Yan and Gao, Xuemei and Dai, Qi and Liu, Bei and others},
  journal={arXiv preprint arXiv:2605.23904},
  year={2026}
}

@article{Dunn2017SearchQAAN,
  title={SearchQA: A New Q\&A Dataset Augmented with Context from a Search Engine},
  author={Matthew Dunn and Levent Sagun and Mike Higgins and V. Ugur G{\"u}ney and Volkan Cirik and Kyunghyun Cho},
  journal={ArXiv},
  year={2017},
  volume={abs/1704.05179},
  url={https://api.semanticscholar.org/CorpusID:11606382}
}

@article{Ma2024SpreadsheetBenchTC,
  title={SpreadsheetBench: Towards Challenging Real World Spreadsheet Manipulation},
  author={Zeyao Ma and Bo-Han Zhang and Jing Zhang and Jifan Yu and Xiao-Kang Zhang and Xiaohan Zhang and Si-Jia Luo and Xi Wang and Jie Tang},
  journal={ArXiv},
  year={2024},
  volume={abs/2406.14991},
  url={https://api.semanticscholar.org/CorpusID:270688285}
}

@article{OpsahlOng2026OfficeQAPA,
  title={OfficeQA Pro: An Enterprise Benchmark for End-to-End Grounded Reasoning},
  author={Krista Opsahl-Ong and Arnav Singhvi and Jasmine Collins and Ivan Zhou and Cindy Wang and Ashutosh Baheti and Owen Oertell and Jacob Portes and Sam Havens and Erich Elsen and Michael Bendersky and Matei A. Zaharia and Xing-Hao Chen},
  journal={ArXiv},
  year={2026},
  volume={abs/2603.08655},
  url={https://api.semanticscholar.org/CorpusID:286378029}
}

@article{Mathew2020DocVQAAD,
  title={DocVQA: A Dataset for VQA on Document Images},
  author={Minesh Mathew and Dimosthenis Karatzas and R. Manmatha and C. V. Jawahar},
  journal={2021 IEEE Winter Conference on Applications of Computer Vision (WACV)},
  year={2020},
  pages={2199-2208},
  url={https://api.semanticscholar.org/CorpusID:220280200}
}

@article{He2026LiveMathematicianBenchAL,
  title={LiveMathematicianBench: A Live Benchmark for Mathematician-Level Reasoning with Proof Sketches},
  author={Lin-Yang He and Qi-Yao Yu and Han-Ze Dong and Baohao Liao and Xin-Xing Xu and Micah Goldblum and Jiang Bian and Nima Mesgarani},
  journal={ArXiv},
  year={2026},
  volume={abs/2604.01754},
  url={https://api.semanticscholar.org/CorpusID:287072015}
}

@article{Shridhar2020ALFWorldAT,
  title={ALFWorld: Aligning Text and Embodied Environments for Interactive Learning},
  author={Mohit Shridhar and Xingdi Yuan and Marc-Alexandre C{\^o}t{\'e} and Yonatan Bisk and Adam Trischler and Matthew J. Hausknecht},
  journal={ArXiv},
  year={2020},
  volume={abs/2010.03768},
  url={https://api.semanticscholar.org/CorpusID:222208810}
}

@misc{qwen3.5,
    title  = {{Qwen3.5}: Towards Native Multimodal Agents},
    author = {{Qwen Team}},
    month  = {February},
    year   = {2026},
    url    = {https://qwen.ai/blog?id=qwen3.5}
}

@misc{qwen3.6-27b,
    title  = {{Qwen3.6-27B}: Flagship-Level Coding in a {27B} Dense Model},
    author = {{Qwen Team}},
    month  = {April},
    year   = {2026},
    url    = {https://qwen.ai/blog?id=qwen3.6-27b}
}

@article{Ni2026Trace2SkillDT,
  title={Trace2Skill: Distill Trajectory-Local Lessons into Transferable Agent Skills},
  author={Jingwei Ni and Yi-Hao Liu and Xin-Peng Liu and Yu-Tao Sun and Meng-Yu Zhou and Pengyu Cheng and Dexin Wang and Er-Chao Zhao and Xiao-Xi Jiang and Guan-Jun Jiang},
  journal={ArXiv},
  year={2026},
  volume={abs/2603.25158},
  url={https://api.semanticscholar.org/CorpusID:286789995}
}

@article{Xia2026SkillRLEA,
  title={SkillRL: Evolving Agents via Recursive Skill-Augmented Reinforcement Learning},
  author={Peng Xia and Jianwen Chen and Han Wang and Jia-Qi Liu and Kaide Zeng and Yu Wang and Siwei Han and Yi-Yang Zhou and Xu-Jiang Zhao and Hai-Feng Chen and Ze-Yu Zheng and Cihang Xie and Huaxiu Yao},
  journal={ArXiv},
  year={2026},
  volume={abs/2602.08234},
  url={https://api.semanticscholar.org/CorpusID:285452037}
}

@article{Charakorn2026DoctoLoRALT,
  title={Doc-to-LoRA: Learning to Instantly Internalize Contexts},
  author={Rujikorn Charakorn and Edoardo Cetin and Shinnosuke Uesaka and Robert Tjarko Lange},
  journal={ArXiv},
  year={2026},
  volume={abs/2602.15902},
  url={https://api.semanticscholar.org/CorpusID:285726292}
}

@article{Charakorn2025TexttoLoRAIT,
  title={Text-to-LoRA: Instant Transformer Adaption},
  author={Rujikorn Charakorn and Edoardo Cetin and Yu-Jin Tang and Robert Tjarko Lange},
  journal={ArXiv},
  year={2025},
  volume={abs/2506.06105},
  url={https://api.semanticscholar.org/CorpusID:279243094}
}

@article{Mu2023LearningTC,
  title={Learning to Compress Prompts with Gist Tokens},
  author={Jesse Mu and Xiang Lisa Li and Noah D. Goodman},
  journal={ArXiv},
  year={2023},
  volume={abs/2304.08467},
  url={https://api.semanticscholar.org/CorpusID:258179012}
}

@article{Chevalier2023AdaptingLM,
  title={Adapting Language Models to Compress Contexts},
  author={Alexis Chevalier and Alexander Wettig and Anirudh Ajith and Danqi Chen},
  journal={ArXiv},
  year={2023},
  volume={abs/2305.14788},
  url={https://api.semanticscholar.org/CorpusID:258865249}
}

@inproceedings{Lester2021ThePO,
  title={The Power of Scale for Parameter-Efficient Prompt Tuning},
  author={Brian Lester and Rami Al-Rfou and Noah Constant},
  booktitle={Conference on Empirical Methods in Natural Language Processing},
  year={2021},
  url={https://api.semanticscholar.org/CorpusID:233296808}
}

@article{Li2021PrefixTuningOC,
  title={Prefix-Tuning: Optimizing Continuous Prompts for Generation},
  author={Xiang Lisa Li and Percy Liang},
  journal={Proceedings of the 59th Annual Meeting of the Association for Computational Linguistics and the 11th International Joint Conference on Natural Language Processing (Volume 1: Long Papers)},
  year={2021},
  pages={4582-4597},
  url={https://api.semanticscholar.org/CorpusID:230433941}
}

@article{Yu2026LatentSkillFI,
  title={LatentSkill: From In-Context Textual Skills to In-Weight Latent Skills for LLM Agents},
  author={Ao Yu and Chenyue Zhou and Tian-Yi Xu and Zihan Guo and Shan Rong and Zhi-Hui Fu and Jun Wang and Wei-Wen Liu and Yong Yu and Wei-Nan Zhang and Jianghao Lin},
  journal={ArXiv},
  year={2026},
  volume={abs/2606.06087},
  url={https://api.semanticscholar.org/CorpusID:288976067}
}

@article{Tao2026SoftSkillBC,
  title={SoftSkill: Behavioral Compression for Contextual Adaptation},
  author={Xi-Jia Tao and Yi-Hua Teng and Xin-Yu Fu and Zi-Rui Liu and Ke-Cheng Chen and Yu-Zhi Zhao and Sui-Yun Zhang and Rui-Zhe Liu and Ling-Peng Kong},
  journal={ArXiv},
  year={2026},
  volume={abs/2606.20333},
  url={https://api.semanticscholar.org/CorpusID:289622003}
}

@article{Ouyang2026SkillOSLS,
  title={SkillOS: Learning Skill Curation for Self-Evolving Agents},
  author={Siru Ouyang and Jun Yan and Yan-Fei Chen and Ru-Jun Han and Zifeng Wang and Bhavana Dalvi and Rui Meng and Chun-Liang Li and Yi-Zhu Jiao and Kai-Wen Zha and Maohao Shen and Vishwanadh Tirumalashetty and George Lee and Jia-Wei Han and Tomas Pfister and Chen-Yu Lee},
  journal={ArXiv},
  year={2026},
  volume={abs/2605.06614},
  url={https://api.semanticscholar.org/CorpusID:288014414}
}

@inproceedings{Zhao2023ExpeLLA,
  title={ExpeL: LLM Agents Are Experiential Learners},
  author={Andrew Zhao and Daniel Huang and Quentin Xu and Matthieu Lin and Y. Liu and Gao Huang},
  booktitle={AAAI Conference on Artificial Intelligence},
  year={2023},
  url={https://api.semanticscholar.org/CorpusID:261048772}
}

@article{Greshake2023NotWY,
  title={Not What You've Signed Up For: Compromising Real-World LLM-Integrated Applications with Indirect Prompt Injection},
  author={Kai Greshake and Sahar Abdelnabi and Shailesh Mishra and Christoph Endres and Thorsten Holz and Mario Fritz},
  journal={Proceedings of the 16th ACM Workshop on Artificial Intelligence and Security},
  year={2023},
  url={https://api.semanticscholar.org/CorpusID:258546941}
}

@article{Lu2026SKILL0IA,
  title={SKILL0: In-Context Agentic Reinforcement Learning for Skill Internalization},
  author={Zhengxi Lu and Zhi-Yuan Yao and Jin-Yang Wu and Chengcheng Han and Qi Gu and Xun-Liang Cai and Weiming Lu and Jun Xiao and Yue-Ting Zhuang and Yong-Liang Shen},
  journal={ArXiv},
  year={2026},
  volume={abs/2604.02268},
  url={https://api.semanticscholar.org/CorpusID:287074131}
}

@article{Wang2024SemanticsAdaptiveAI,
  title={Semantics-Adaptive Activation Intervention for LLMs via Dynamic Steering Vectors},
  author={Weixuan Wang and Jingyuan Yang and Wei Peng},
  journal={ArXiv},
  year={2024},
  volume={abs/2410.12299},
  url={https://api.semanticscholar.org/CorpusID:273375526}
}

@article{Rimsky2023SteeringL2,
  title={Steering Llama 2 via Contrastive Activation Addition},
  author={Nina Rimsky and Nick Gabrieli and Julia Schulz and Meg Tong and Evan Hubinger and Alexander Matt Turner},
  journal={ArXiv},
  year={2023},
  volume={abs/2312.06681},
  url={https://api.semanticscholar.org/CorpusID:266174252}
}

@inproceedings{Turner2023SteeringLM,
  title={Steering Language Models With Activation Engineering},
  author={Alexander Matt Turner and Lisa Thiergart and Gavin Leech and David S. Udell and Juan J. Vazquez and Ulisse Mini and Monte Stuart MacDiarmid},
  year={2023},
  url={https://api.semanticscholar.org/CorpusID:261049449}
}

@inproceedings{Gurgurov2026CompositionalAS,
  title={Compositional Activation Steering Across Languages and Behaviors with Contextual Gates},
  author={Daniil Gurgurov and Akansh Maurya and Josef van Genabith and Simon Ostermann and Hitomi Yanaka},
  year={2026},
  url={https://api.semanticscholar.org/CorpusID:293801699}
}

@inproceedings{LopezPaz2016UnifyingDP,
  title={Unifying Distillation and Privileged Information},
  author={David Lopez-Paz and L{\'e}on Bottou and Bernhard Sch{\"o}lkopf and Vladimir Vapnik},
  booktitle={International Conference on Learning Representations},
  year={2016},
  url={https://arxiv.org/abs/1511.03643}
}

@article{Snell2022LearningDC,
  title={Learning by Distilling Context},
  author={Charlie Snell and Dan Klein and Ruiqi Zhong},
  journal={ArXiv},
  year={2022},
  volume={abs/2209.15189},
  url={https://arxiv.org/abs/2209.15189}
}

@inproceedings{Dubois2020LearningOR,
  title={Learning Optimal Representations with the Decodable Information Bottleneck},
  author={Yann Dubois and Douwe Kiela and David J. Schwab and Ramakrishna Vedantam},
  booktitle={Advances in Neural Information Processing Systems},
  year={2020},
  volume={33},
  url={https://arxiv.org/abs/2009.12789}
}

@misc{qwen36_35b_a3b,
    title = {{Qwen3.6-35B-A3B}: Agentic Coding Power, Now Open to All},
    url = {https://qwen.ai/blog?id=qwen3.6-35b-a3b},
    author = {{Qwen Team}},
    month = {April},
    year = {2026}
}

@article{Yao2022ReActSR,
  title={ReAct: Synergizing Reasoning and Acting in Language Models},
  author={Shun-Yu Yao and Jeffrey Zhao and Dian Yu and Nan Du and Izhak Shafran and Karthik Narasimhan and Yuan Cao},
  journal={ArXiv},
  year={2022},
  volume={abs/2210.03629},
  url={https://api.semanticscholar.org/CorpusID:252762395}
}

@article{Schick2023ToolformerLM,
  title={Toolformer: Language Models Can Teach Themselves to Use Tools},
  author={Timo Schick and Jane Dwivedi-Yu and Roberto Dess{\`i} and Roberta Raileanu and Maria Lomeli and Eric Hambro and Luke Zettlemoyer and Nicola Cancedda and Thomas Scialom},
  journal={ArXiv},
  year={2023},
  volume={abs/2302.04761},
  url={https://api.semanticscholar.org/CorpusID:256697342}
}

@article{Yang2024SWEagentAI,
  title={SWE-agent: Agent-Computer Interfaces Enable Automated Software Engineering},
  author={John Yang and Carlos E. Jimenez and Alexander Wettig and Kilian Adriano Lieret and Shun-Yu Yao and Karthik R. Narasimhan and Ofir Press},
  journal={ArXiv},
  year={2024},
  volume={abs/2405.15793},
  url={https://api.semanticscholar.org/CorpusID:270063685}
}

@article{Jiang2026SoKAS,
  title={SoK: Agentic Skills - Beyond Tool Use in LLM Agents},
  author={Yan-Na Jiang and De-Long Li and Hai Deng and Baihe Ma and Xu Wang and Qin Wang and Guang-Sheng Yu},
  journal={ArXiv},
  year={2026},
  volume={abs/2602.20867},
  url={https://api.semanticscholar.org/CorpusID:286001509}
}

@inproceedings{Huang2025WinningGA,
  title={Winning Gold at IMO 2025 with a Model-Agnostic Verification-and-Refinement Pipeline},
  author={Yichen Huang and Lin F. Yang},
  year={2025},
  url={https://api.semanticscholar.org/CorpusID:280045605}
}

@misc{anthropic2025agentskills,
  author       = {{Anthropic}},
  title        = {Equipping Agents for the Real World with Agent Skills},
  year         = {2025},
  month        = oct,
  day          = {16},
  url          = {https://www.anthropic.com/research/equipping-agents-for-the-real-world-with-agent-skills},
  note         = {Accessed: 2026-06-26}
}

@article{Li2026SkillsBenchBH,
  title={SkillsBench: Benchmarking How Well Agent Skills Work Across Diverse Tasks},
  author={Xiangyi Li and Wen-Bo Chen and Yimin Liu and Sheng-Han Zheng and Xiaokun Chen and Yifeng He and Yubo Li and B. You and Haotian Shen and Jiankai Sun and Shu-Yi Wang and Qun-Hong Zeng and Di Wang and Xuandong Zhao and Xiaojun Wu and Yuan-Li Wang and Roey Ben Chaim and Zong-Lin Di and Yi Gao and Jun-Wei He and Yizhuo He and Li-Qiang Jing and Lu-Yang Kong and Xin Lan and Jia-Chen Li and Songlin Li and Yijiang Li and Yue Lin and Xinyi Liu and Xuan-Qing Liu and Hao Lyu and Ze-Xiong Ma and Bowei Wang and Runhui Wang and Tianyu Wang and Wengao Ye and Yue Zhang and Boqin Yuan and Han-Wen Xing and Yingying Xue and Steven Dillmann and Han Lee},
  journal={ArXiv},
  year={2026},
  volume={abs/2602.12670},
  url={https://api.semanticscholar.org/CorpusID:285606595}
}

\clearpage
\appendix


\section{\skillcompressor and \texorpdfstring{\skillinfuser}{Skill Infuser} Architecture}
\label{sub:appendix_compressor}

We describe the architectures that implement the compression and steering mechanisms in \autoref{sec:method}.
The \skillcompressor is shared across skills and tasks, while each decoder layer has an independent \skillinfuser.
All infusers access the same compact skill $Z_s$, which is reusable across queries and generation steps without adding skill text to the input context.

\paragraph{\skillcompressor.}
The compressor maps the skill representations $R_s$ into $K$ vectors through learned slot aggregation.
It first projects $R_s$ to an internal width of 1024 and initializes $K=32$ trainable slots.
Two compression blocks then refine these slots, each using cross attention over the projected skill representations followed by a feedforward network.
Both operations use layer normalization before the transformation and a residual connection around it.
Each block has independent parameters, eight attention heads, and a feedforward hidden width of 4096 with GELU activation.
A final layer normalization and projection map the slots back to the LLM hidden dimension $d$ to produce $Z_s$.
The initial slots are shared across skills, while attention to $R_s$ makes the resulting compact vectors specific to each skill.

\paragraph{\skillinfuser[s].}
Each infuser applies cross attention after a complete frozen decoder block, using the normalized hidden states as queries and $Z_s$ as keys and values.
The attention operates at bottleneck width $w=256$ with $h=8$ heads.
An output projection maps the retrieved information back to dimension $d$ before the residual update described in \autoref{sub:method_inference}.
The infuser uses bias free projections and contains no additional feedforward network or scalar gate.
We initialize the output projection to zero, so the infuser initially preserves the frozen LLM's hidden states.
Independent parameters across layers allow each infuser to retrieve guidance according to its current representations, while joint training with the compressor aligns the compact skill with these interventions.

\section{Supplementary Results of Time-to-First-Token}
\label{sec:appendix_ttft}
\begin{table*}[t]\small
\centering
\begin{tabular}{lcccccc} 
\toprule
        & \alfworld      & \docvqa        & \officeqa      & \searchqa      & \livemath      & \spreadsheetbench \\ \midrule
\noskill & 142.09 ± 3.75 & 615.66 ± 3.69 & 162.81 ± 2.36 & 189.09 ± 3.36 & 135.60 ± 3.62 & 151.34 ± 1.95    \\
\llmskill & 341.11 ± 7.55 & 723.52 ± 4.76 & 249.28 ± 3.63 & 326.89 ± 3.98 & 180.83 ± 4.64 & 341.25 ± 4.35    \\
\ours    & 153.30 ± 7.09 & 625.67 ± 164.75 & 179.46 ± 7.81 & 217.61 ± 7.90 & 145.41 ± 3.19 & 163.08 ± 2.45    \\ \bottomrule
\end{tabular}
\caption{Time to first token of \noskill, \llmskill, and \ours on \qwennine across six benchmarks. Each entry reports the mean and standard deviation in milliseconds over 1,000 repeated measurements. Lower values indicate shorter latency.}
\label{tab:ttft}
\end{table*}

We supplement the TTFT analysis in \autoref{sec:analysis} with results for each benchmark in \autoref{tab:ttft}.
We compare \noskill, \llmskill, and \ours on \qwennine, reporting the mean and standard deviation in milliseconds over 1,000 repeated measurements.
TTFT measures the delay before the first response token and does not describe the time required to generate the complete response.
\ours has lower mean TTFT than \llmskill on every benchmark, while retaining a small latency overhead relative to \noskill.
The largest relative reductions appear on \alfworld and \spreadsheetbench, which also have the longest skill descriptions in \autoref{tab:token_compression}.
The reduction is smallest on \docvqa, whose skill description is the shortest.
The standard deviations also show that lower mean latency does not imply lower variability.

\section{Supplementary Results of Skill Variants}
\label{sec:appendix_variants}
\begin{table*}[t] \small
\centering
\begin{tabular}{lcccccc}
\toprule
                       & \alfworld & \docvqa & \officeqa & \searchqa & \livemath       & s\spreadsheetbench \\ \midrule
All Variants           & 42.54	  & 81.02   & 22.67	  & 76.64	 & 32.00	      & 20.71  \\
Original skill only    & 23.88    & 80.21  & 20.93    & 69.79    & 36.00          & 14.93            \\
Original + paraphrase  & 29.85    & 80.75  & 23.26    & 70.36    & 29.60          & 17.86            \\
Original + compression & 32.84    & 79.95  & 20.35    & 76.14    & 36.80          & 15.00            \\
Original + reorder     & 33.58    & 81.02  & 20.47    & 74.29    & 33.60          & 15.71            \\
Original + subskill    & 20.90    & 79.68  & 20.93    & 69.29    & 38.40          & 18.93           \\ \bottomrule
\end{tabular}
\caption{Accuracy of \ours on \qwennine with different skill variants used for training. Each row combines the original skills with the indicated variant type. All Variants includes paraphrasing, compression, reordering, and subskill extraction. All scores are percentages.}
\label{tab:variants}
\end{table*}

We supplement the skill variant analysis in \autoref{sec:analysis} with results for each benchmark in \autoref{tab:variants}.
We compare training with the original skills alone, adding one variant type, and combining all four types on \qwennine.
The variants include paraphrasing, compression, reordering, and subskill extraction, as described in \autoref{sec:experiments_setup}.

Combining all four types improves accuracy over the original skills alone on five of the six benchmarks.
It achieves the highest accuracy among these settings on \alfworld, \searchqa, and \spreadsheetbench, and ties with reordering on \docvqa.
The best variant setting nevertheless differs across tasks.
Paraphrasing gives the highest accuracy on \officeqa, while subskill extraction performs best on \livemath but reduces accuracy on \alfworld relative to the original skills alone.
These differences suggest that individual transformations preserve useful guidance to different degrees across tasks.
Combining variants gives the highest average accuracy, as shown in \autoref{fig:skill_variants}, although it does not improve every task.

\section{Supplementary Results of Token Budget}
\label{sec:appendix_token_budget}
\begin{table*}[t] \small
\centering
\begin{tabular}{lccccccc}
    \toprule
token budget  & $\avgall$ & \alfworld & \docvqa & \officeqa & \searchqa & \livemath & \spreadsheetbench \\ \midrule
4           & 44.81   & 42.54    & 79.68  & 16.28    & 74.00    & 36.00    & 20.36            \\
8           & 43.91   & 35.82    & 80.48  & 19.77    & 74.21    & 29.60    & 23.57            \\
16          & 49.06   & 47.01    & 80.21  & 20.93    & 77.57    & 47.20    & 21.43            \\
24          & 44.82   & 41.04    & 78.88  & 21.51    & 73.36    & 32.00    & 22.14            \\
32          & 45.93   & 42.54    & 81.02  & 22.67    & 76.64    & 32.00    & 20.71            \\
40          & 44.96   & 43.28    & 82.35  & 20.93    & 75.71    & 26.40    & 21.07            \\
48          & 45.18   & 42.54    & 81.02  & 12.21    & 74.14    & 37.60    & 23.57           \\ \bottomrule
\end{tabular}
\caption{Accuracy of \ours on \qwennine with different latent token budgets $K$. Each skill is represented by $K$ continuous vectors. $\avgall$ denotes mean accuracy across the six benchmarks.}
\label{tab:token_budget}
\end{table*}

We supplement the token budget analysis in \autoref{sec:analysis} with results for each benchmark in \autoref{tab:token_budget}.
We vary $K$ from 4 to 48 on \qwennine while fixing the skill representation extraction layer at $\ell=24$.
Average accuracy peaks at $K=16$, which also gives the highest accuracy on \alfworld, \searchqa, and \livemath among the tested budgets.
The highest average accuracy also does not ensure improvements on every benchmark.
Although $K=16$ gives the best average result, its accuracy on \officeqa falls below \noskill in \autoref{tab:main}.
In contrast, $K=32$ improves over \noskill on all six benchmarks.
This comparison supports the default choice in \autoref{sec:analysis}, which favors consistent gains across tasks over the highest average score.

\end{document}